\documentclass[10pt,journal,compsoc]{IEEEtran}

\ifCLASSOPTIONcompsoc
  \usepackage[nocompress]{cite}
\else
  \usepackage{cite}
\fi
\ifCLASSINFOpdf
\else
\fi
\usepackage{amsmath,amsfonts}
\usepackage{algorithmic}
\usepackage{algorithm}
\usepackage{array}
\usepackage{textcomp}
\usepackage{stfloats}
\usepackage{url}
\usepackage{verbatim}
\usepackage{graphicx}
\usepackage{cite}
\usepackage{tcolorbox}
\definecolor{customblue}{RGB}{31, 107, 175}
\definecolor{mygray}{gray}{0.9} 
\definecolor{softblue}{RGB}{240, 248, 255} 
\newcommand{\figref}[1]{Figure~\ref{#1}}
\newcommand{\tabref}[1]{Table~\ref{#1}}

\usepackage{xcolor}

 \usepackage{xspace} 
\usepackage{booktabs}
\usepackage{amssymb}
\usepackage{subcaption}
\usepackage{tabularx}
\usepackage[misc]{ifsym}
\usepackage{multirow}
\usepackage{colortbl} 
\usepackage[colorlinks=true, citecolor=blue, linkcolor=red, urlcolor=cyan]{hyperref}
\DeclareRobustCommand{\OurMethod}{\textsc{Cake+}}
\begin{document}

\tcbset{
    mybox/.style={
        colframe=darkgray,          
        colback=darkgray!10,        
        coltitle=white,         
        colbacktitle=darkgray,      
        boxrule=0.5mm,          
        arc=3mm,                
        width=\linewidth,       
        left=1mm,               
        right=1mm,              
        top=1mm,                
        bottom=1mm,             
    }
}

\title{Knowledge Circuits for Knowledge Manipulation in Large Language Models}
\author{
    Yunzhi~Yao$^1$,
    Ningyu~Zhang$^1$\textsuperscript{\Letter}, 
    Buqiang~Xu$^1$,
    Hao~Deng$^1$,
    Xu~Wang$^2$, \\
    Shumin~Deng$^1$,
    Mengru Wang$^1$,
    Xiang Wang$^3$, 
    Huajun~Chen$^1$ 
    \\
    $^1$ Zhejiang University 
$^2$ HongKong Univesity \\
$^3$ University of Science and Technology of China \\
    \thanks{\Letter~: Corresponding to zhangningyu@zju.edu.cn\\
    Code is available at https://github.com/zjunlp/CaKE+}
}




\IEEEtitleabstractindextext{
\begin{abstract}
Knowledge editing aims to update the factual knowledge of large language models (LLMs) without full retraining, while preserving unrelated knowledge and general capabilities. Recent methods inspired by the `FFN-as-memory' view have achieved promising results on single-hop factual editing. 
However, their edited knowledge often fails to generalize to downstream reasoning scenarios, particularly multi-hop questions that require the updated fact to be composed with other pieces of knowledge.
In this paper, we study knowledge editing from a circuit-level perspective. 
We argue that factual knowledge should not be understood solely as localized FFN memories, but rather as computations supported by distributed circuits involving information extraction, routing, and integration.
Our analysis of knowledge circuits reveals that FFN-centered editing methods may update local associations without ensuring that the new knowledge is accessible to the reasoning pathways that depend on it. 
Motivated by this finding, we propose CaKE+, a continual editing method that incorporates circuit-level constraints into the editing process.
CaKE+ first constructs circuit-aware data aligned with the model's multi-hop reasoning procedure, and then identifies batch-level critical circuit components to guide constrained parameter updates. 
Experiments on continual editing benchmarks demonstrate that CaKE+ substantially improves the use of edited knowledge in multi-hop question answering, while maintaining locality and general capability preservation. 
These results indicate that mechanistic interpretability can serve not only as an analysis tool, but also as a principled basis for designing more reliable knowledge editing methods.
\end{abstract}

}

\maketitle

\IEEEdisplaynontitleabstractindextext
\IEEEpeerreviewmaketitle

\IEEEraisesectionheading{\section{Introduction}}
\label{sec:intro}
\IEEEPARstart{L}{arge} language models (LLMs) have demonstrated remarkable capabilities across diverse tasks~\cite{yang2025qwen3,dubey2024llama,openai2021introducing,guo2025deepseek}, achieving performance that rivals or even exceeds human experts.
However, their practical deployment faces a critical bottleneck: parametric knowledge remains static after pretraining.
Consequently, models struggle to keep pace with evolving real-world information, and their propensity for hallucinations further undermines reliability.
To address the necessity for continuously evolving LLMs in a dynamic world, deeply understanding the inner mechanisms of knowledge representation is critical.
By viewing these models through the lens of their underlying learning dynamics, we can empower models to achieve robust lifelong knowledge learning.

\begin{figure}
    \centering
    \includegraphics[width=0.85\linewidth]{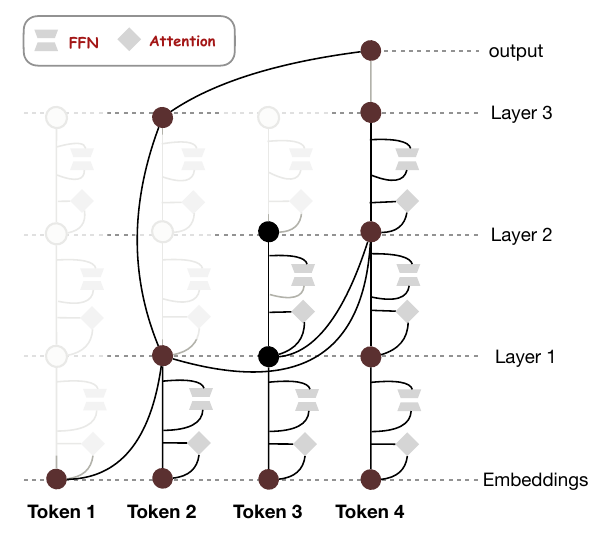}
    \caption{An example of a circuit in LLM.}
    \label{fig:intro}
\end{figure}
Recently, Knowledge Editing (KE) has emerged as a promising solution for precisely updating model knowledge without the prohibitive cost of retraining~\cite{mitchell2021fast,wang2024wise,jiang2025anyedit}.
Foundational research posits that Feed-Forward Networks (FFNs) in Transformers function as key-value memories~\cite{geva2020transformer}, with specific `knowledge neurons'~\cite{dai2022knowledge} responsible for storing factual associations.
Building on these mechanistic insights, researchers have attempted to edit knowledge by modifying these critical components without compromising other abilities~\cite{rome}.
Current methods generally fall into two paradigms: methods like ROME~\cite{rome}, derived from causal tracing, modify FFNs in specific layers (often early-to-mid layers) using least-squares minimization; conversely, approaches such as WISE and Grace introduce adapters in later FFN layers, positing that these components play a more decisive role in final output generation.

\begin{figure*}
    \centering
    \includegraphics[width=\linewidth]{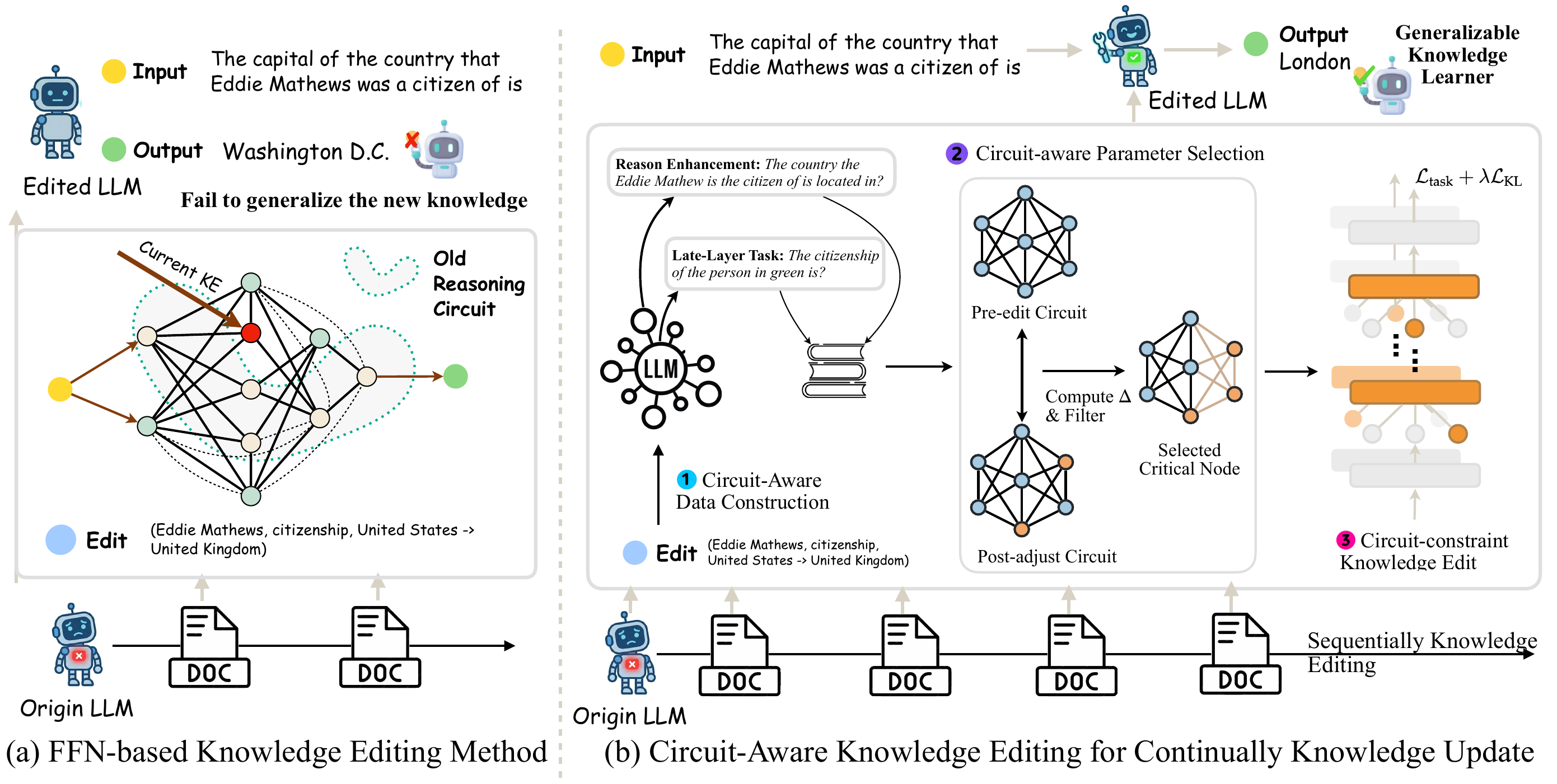}
    \caption{The current edit cannot propagate the new knowledge to the reasoning circuit for multi-hop reasoning. We propose a circuit-aware edit to improve the model's multi-hop reasoning performance involving the updated knowledge.}
    \label{fig:overview}
\end{figure*}

Although existing KE methods achieve success on simple factual updates~\cite{yao2023editing,zhang2024comprehensive}, they struggle to balance locality with the preservation of unrelated knowledge and general abilities~\cite{gu2024model,gupta-etal-2024-model}.
Moreover, these methods exhibit fundamental limitations: they frequently induce excessive surface-level pattern matching and propagate inconsistently through related knowledge structures, failing to support downstream reasoning tasks~\cite{cohen2024evaluating,qin2024does,yao2023editing}.
For instance, in \figref{fig:overview}, after editing `\emph{Eddie Mathews, citizenship, United States $\to$ United Kingdom}', models correctly answer direct queries but fail multi-hop reasoning like `\emph{The capital of the country that Eddie Mathews was a citizen of is?}' (still outputting `\emph{Washington D.C.}'). 

In this work, we aim to introduce a sequential and generalizable knowledge editing method, enabling more robust updates for real-world objects.
We attribute the aforementioned limitations to a fundamental misalignment between current KE strategies and the intrinsic knowledge representation architectures of LLMs~\cite{Yao_2025}.
Previous studies have largely treated the `FFN-as-key-value-memory' hypothesis as the keystone of editing, tending to modify isolated FFNs within single or limited layers.
However, recent advances in mechanistic interpretability reveal that model behaviors are rarely localized to single components.
Instead, specific capabilities can be reduced to sparse computational subgraphs known as \textit{circuits}~\cite{elhage2021mathematical}.
As illustrated in Figure \ref{fig:intro}, these circuits represent the functional pathways formed by the interaction of specific attention heads and FFNs.
Seminal works have successfully mapped these circuits in tasks such as Indirect Object Identification (IOI)~\cite{wang2022interpretability}, arithmetic reasoning~\cite{stolfo2023causal}, and docstring generation~\cite{conmy2023automated}.
These findings suggest that knowledge is not merely relied on in static critical layers but also undergoes a systematic process to generate the final answer. \looseness=-1

To develop a robust knowledge editing method, it is essential to understand how LLMs leverage their internal knowledge during reasoning.
We therefore conduct a deep analysis of the `knowledge circuits' within LLMs, specifically focusing on multi-hop reasoning.
In contrast to single-hop circuits, where LLMs typically employ an `emerge-then-select' procedure~\cite{geva2023dissecting},multi-hop reasoning necessitates a more complex information flow~\cite{biran-etal-2024-hopping}.
We observe that early layers handle the first hop by extracting the bridge entity at the end-token position.
This bridge entity, combined with the relation information of the second hop, is then routed to the last token position within the middle layers.
Subsequently, later layers utilize this aggregated information at the last token position to complete the reasoning process.
Crucially, our analysis of reasoning failures indicates that breakdowns occur when this routing is disrupted, specifically, when critical entity-relation signals at the last token are either misdirected or too attenuated to trigger the correct output.
Guided by these findings, we elucidate the intrinsic limitations of current `FFN-based' knowledge editing methods.
We argue that by modifying isolated FFNs, existing approaches alter only a singular fragment of a distributed knowledge circuit.
While such subtle changes may enhance the signal for a specific fact at a local position, the broader reasoning circuit often remains intact, continuing to rely on stale information.

To address these issues, we propose \textbf{CaKE+}, a novel circuit-level knowledge editing method designed to continuously update LLMs while guaranteeing the preservation of general model capabilities.
CaKE+ comprises three key stages: circuit-aware data construction, critical component identification, and circuit-guided knowledge editing.
(i) \textit{Circuit-Aware Data Construction}: Based on our analysis of reasoning failures, we construct data specifically designed to enhance knowledge integration and propagation in later layers. This includes two tasks: reason enhancement and later-layer task, as shown in Figure~\ref{fig:overview}.
(ii) \textit{Critical Component Identification}: We identify the specific circuit components responsible for the targeted knowledge. This ensures that editing is confined to a sparse, relevant subset of parameters, thereby minimizing side effects on unrelated knowledge.
(iii) \textit{Circuit-Constraint Knowledge Editing}: We update these critical components using Low-Rank Adaptation (LoRA) with a calibrated loss function. Furthermore, we merge these updated parameters into the model's original weights, preventing parameter increase and preserving the model's performance on general tasks.
Finally, we demonstrate that CaKE+ effectively handles realistic knowledge updates beyond standard editing benchmarks.
Evaluations on SimpleQA and AntiLeakBench show that CaKE+ achieves superior performance in both continuous editing and general reasoning scenarios.

The remainder of this paper is organized as follows.
In Section~\ref{sec:preliminary}, we establish the preliminaries of knowledge circuits and delineate the specific information flow governing multi-hop reasoning.
We further diagnose the mechanistic causes underlying why models fail to conduct reasoning even when they possess the requisite single-hop knowledge.
Section~\ref{sec:method} theoretically analyzes the limitations of current FFN-based editing paradigms and introduces our proposed framework, CaKE+.
Finally, Section~\ref{sec:exp} presents comprehensive experiments and a detailed analysis of our method's efficacy in continuous editing scenarios.
Our contributions are summarized as follows:
\begin{itemize}
\item We unravel the circuit in LLMs that are responsible for the knowledge manipulation and the reasoning mechanism. We then analyze the limitations of previous layer-specific FFN-based knowledge editing methods and show the failure propagation of new knowledge.
\item We propose CaKE+, a continuous knowledge editing method designed to enhance the multi-hop reasoning capability of the edited knowledge without degrading general performance. 
\item We design three key modules: circuit-aware data construction, circuit identification, and target-knowledge-constraint injection. These modules underpin the scalability and generality of CaKE+.
\item Extensive evaluations demonstrate that CaKE+ achieves better performance on multi-hop knowledge editing benchmarks, including MQuAKE-T, HalluEdit, and WikibigEdit, outperforming existing baselines in both reliability and reasoning retention. \looseness=-1
\end{itemize}

Compared with the preliminary conference version~\cite{cake}, CaKE+ introduces several substantial improvements.
First, we conduct a deeper analysis of knowledge circuits to theoretically validate the stability and efficacy of circuit-level updates.
The most notable advancement is the support for \textit{continual knowledge editing}, which significantly improves multi-hop reasoning accuracy under sequential update settings compared to previous methods.
To achieve robust and generalizable sequential editing, we introduce two additional key modules: \textit{Circuit-Guided Updating} and \textit{Knowledge-Constraint Injection}.
These techniques enhance model robustness, leading to demonstrated improvements in both generation quality and controllability.
Furthermore, we provide comprehensive ablation studies and visualizations to substantiate the effectiveness of our approach.
Finally, CaKE+ achieves superior performance on standard editing benchmarks, demonstrating its suitability for more complex, real-world applications compared to the original version.

\section{Related Work}
\label{sec:related}

\noindent\textbf{Knowledge Editing.} 
Knowledge editing \cite{DBLP:conf/acl/PowellGH24,DBLP:conf/emnlp/000400CZ024,DBLP:conf/emnlp/RoznerBWL24,DBLP:conf/emnlp/ZhangY0RWC24,huang2024reasons,guo2024mechanistic,DBLP:journals/csur/WangZLZCL25,li2024understanding,DBLP:journals/corr/abs-2401-10471,DBLP:conf/emnlp/HsuehHLLFHC24,feng2025geoedit,lampinen2025generalization} has emerged as a promising approach for updating models in an ever-changing world. 
Seminal works such as ROME~\cite{rome} and MEMIT~\cite{mengmass} operate under the `Locate-and-Edit' paradigm. 
They identify early-layer feed-forward networks as the primary location for factual knowledge storage and update these associations by solving a least-squares minimization problem to modify the weight matrices.
However, these methods face significant challenges in continuous editing settings. 
Repeated modifications often lead to catastrophic forgetting and performance collapse~\cite{cai2024edit,zhang2025uncovering,wang2025revealing}, primarily because the accumulated weight updates cause the model parameters to drift significantly from their pre-trained distribution~\cite{ma2024neighboring,yang2024butterfly}.
To mitigate these stability issues, recent approaches have introduced constraints on weight modification.
For instance, PRUNE~\cite{ma2025perturbationrestrained} restricts updates based on the condition number of the weight matrix, while AlphaEdit~\cite{AlphaEdit} employs null-space projection to ensure updates remain orthogonal to existing knowledge representations, thereby preserving model stability.
In contrast to modifying existing weights, a distinct paradigm focuses on introducing additional parameters, often targeting later layers.
Inspired by analyses suggesting that late-layer FFNs play a decisive role in the final token prediction (rather than just storage), methods like GRACE~\cite{grace}, T-Patcher~\cite{tpatcher}, and WISE~\cite{wang2024wise} adopt an additive approach.
These techniques insert new neurons or adapters into the FFNs of later layers to override the model's output for specific triggers.
Despite the success on these sequential editing, current methods frequently fail to generalize these updates to complex downstream tasks, particularly in multi-hop reasoning scenarios where the edited knowledge must be dynamically integrated into a broader reasoning chain~\cite{cohen2024evaluating,qin2024does}, which is the main research question in our work.

\noindent\textbf{Knowledge Mechanism.}
Understanding knowledge mechanisms in LLMs encode and utilize knowledge is crucial for developing robust editing methods and advancing toward trustworthy artificial general intelligence (AGI)~\cite{wang2024knowledge,DBLP:conf/nips/ZhouLX0SMMEYYZG23}. 
Current approaches to investigate these mechanisms fall into two categories: observational and interventional techniques. 
Observational methods include probing, where a classifier is trained on internal representations to diagnose knowledge encoding~\cite{DBLP:journals/coling/Belinkov22,DBLP:journals/tacl/ElazarRJG21,DBLP:journals/corr/abs-2305-01610,DBLP:conf/satml/RaukerHCH23}, and the logit lens, which projects hidden states to vocabulary probabilities via token unembedding to trace information flow~\cite{logitlens,DBLP:journals/corr/abs-2303-08112,DBLP:conf/conll/PalSYWB23,DBLP:conf/coling/DinKCG24,DecoderLens}. 
Interventional methods identify causal components through targeted manipulations, such as causal mediation analysis~\cite{DBLP:conf/nips/VigGBQNSS20}, causal tracing~\cite{rome}, interchange interventions~\cite{DBLP:conf/icml/GeigerWLRKIGP22}, activation patching~\cite{wang2022interpretability}, path patching~\cite{DBLP:journals/corr/abs-2304-05969}, and causal scrubbing~\cite{CausalScrubbing}. 
In this work, we focus on elucidating the knowledge mechanisms underlying multi-hop reasoning in LLMs, and we utilize both the observational and interventional techniques.

\noindent\textbf{Circuit Analysis.} 
Circuit analysis, the frontier of mechanistic interpretability, aims to reverse-engineer LLMs by decomposing complex model behaviors into sparse computational subgraphs, or ``circuits''~\cite{olah2020zoom, elhage2021mathematical,DBLP:conf/emnlp/FerrandoV24}.
A circuit typically consists of a set of attention heads and Multi-Layer Perceptrons linked by the residual stream, where specific components perform identifiable logical operations.
Early research in this domain was largely hypothesis-driven, successfully identifying fundamental primitives such as ``induction heads'' for in-context copying~\cite{olsson2022context} and mapping precise node-level interactions for the Indirect Object Identification (IOI) task, which revealed specialized components like ``Name Mover Heads'' and ``S-Inhibition Heads''~\cite{wang2022interpretability}.
To scale this analysis beyond toy tasks, the field has shifted towards automated circuit discovery.
Techniques such as Automated Circuit Discovery (ACDC)~\cite{conmy2023automated} and Edge Attribution Patching (EAP)~\cite{eap} utilize activation patching and gradient-based approximations to efficiently prune irrelevant edges.
These automated methods have enabled the mapping of circuits for more abstract capabilities, including arithmetic reasoning~\cite{stolfo2023mechanistic}, the ``greater-than'' comparison task~\cite{DBLP:conf/nips/0001LV23}, and logical deduction~\cite{hou2023towards}.
More recently, researchers have begun to investigate the intersection of circuits and factual knowledge, identifying components responsible for relation extraction and factual recall~\cite{ge2024circuits,lieberum2023does}.
However, a critical gap remains: existing research predominantly treats circuits as \textit{static} structures to be observed.
The dynamic interplay between circuit mechanisms and knowledge editing has not been systematically explored.
In this work, we bridge this gap by not only mapping the multi-hop reasoning circuit but also leveraging this structural understanding to guide precise, robust model updates. \looseness=-1

\section{Preliminary Study}
\label{sec:preliminary}
\subsection{Transformer Fundamentals}
\label{sec:transformer_fundamentals}
The backbone of modern large language models is the Transformer architecture \cite{vaswani2017attention}, specifically the decoder-only variant used in models such as GPT. 
Given an input sequence of tokens, the model maps them to dense vectors via an embedding matrix $I$. 
The core computation occurs over a sequence of $L$ layers, each processing a hidden state $\mathbf{h} \in \mathbb{R}^d$. 
The input to the first layer, denoted as the residual stream $R_0$, is the sum of the token embeddings and positional encodings.
Each layer $l$ consists of two primary sub-layers: the Multi-Head Self-Attention (MHSA) mechanism and the Feed-Forward Network (FFN). 
Crucially, Transformers employ residual connections, meaning the output of a sub-layer is added to its input. 
This allows us to view the model as iteratively updating a central information carrier, the residual stream. 
While the attention layers facilitate information flow between different token positions (capturing contextual correlations), the FFN layers operate on each token position independently.

\subsection{FFN as Key-Value Memory}
\label{sec:ffn_memory}
Building on the distinction that FFNs process tokens independently, these layers, which constitute approximately two-thirds of a Transformer's parameters, are widely hypothesized to serve as the primary repository for factual knowledge \cite{geva2020transformer, dai2022knowledge}.
Formally, an FFN layer consists of two linear transformations separated by a non-linear activation function $\sigma(\cdot)$. 
It processes the input hidden state $\mathbf{h}$ from the residual stream as:
\begin{equation}
    \text{FFN}(\mathbf{h}) = \sigma(\mathbf{h} W_1 + \mathbf{b}_1) W_2 + \mathbf{b}_2
\end{equation}
Mechanistic interpretability studies \cite{geva2020transformer, geva2022transformer} conceptually map this operation to a Key-Value memory network. 
In this framework, the first weight matrix $W_1$ acts as a set of \textit{keys} that detect specific semantic patterns or features in the input. 
When a pattern matches, the corresponding neurons activate, prompting the second matrix $W_2$ to output the associated \textit{values}. 
These values represent vectors that are written back into the residual stream, effectively promoting specific tokens in the output vocabulary or shifting the semantic representation.
This interpretation serves as the theoretical foundation for numerous model editing techniques. 
For instance, \cite{rome} identify specific knowledge blocks within FFNs that encode factual associations (e.g., \textit{Paris} $\rightarrow$ \textit{France}) and propose modifying $W_2$ to alter these associations directly. 
Consequently, the FFN is viewed not merely as a computational unit, but as a modifiable database of factual assertions.
\subsection{A Circuit View of Knowledge Use}
The FFN-as-memory view provides an intuitive explanation for how factual associations may be stored in Transformer models. 
However, factual knowledge is not only stored, but also needs to be retrieved, routed, and composed during inference\cite{geva2023dissecting,chughtai2024summing}. 
This is especially important for reasoning-intensive tasks, where the model must first recover an intermediate entity and then use it as the input to subsequent computation.

From this perspective, knowledge recall can be better understood as a circuit-level process\cite{elhage2021mathematical,wang2022interpretability}. 
A knowledge circuit consists of a sparse set of attention heads and MLP modules that jointly support a target behavior\cite{yao2024knowledge}. 
Attention heads mainly mediate information flow across token positions, while MLPs transform and enrich the representations written into the residual stream\cite{chughtai2024summing}. 
Together, these components form a computational path through which entity and relation information is accumulated, transported, and finally decoded.
This circuit view complements the FFN-as-memory hypothesis. 
While FFNs may encode factual associations, whether these facts can influence the final prediction depends on whether the relevant representations are routed to the right position at the right layer. 
Consequently, an edit that only modifies local FFN parameters may succeed on direct factual queries but still fail when the updated knowledge must be used in downstream reasoning. 
This motivates our later analysis of circuit stability and multi-hop reasoning circuits, where we examine whether the critical components and information pathways remain usable under model evolution and knowledge editing.

\subsection{Circuit Stability Under Model Evolution}
\label{sec:circuit_shift}
In this work, we aim to identify and utilize the circuit responsible for reasoning capabilities.
However, before applying circuit-based interventions, we must verify a critical prerequisite for practical editing: the \textit{stability} of these knowledge structures. 
If the physical parameters encoding specific facts shift dramatically during standard model updates, edits applied to the base model would provide only ephemeral fixes, undermining long-term maintainability. 
Therefore, we investigate whether `knowledge circuits' persist as the model evolves through different training stages.
We propose the following hypothesis regarding the robustness of these mechanisms:
\begin{tcolorbox}[colframe = customblue, colback = customblue!5]
\textbf{Hypothesis: Structural Stability.} 
\textit{For a given pre-trained model $M_{PT}$, the core parameters (nodes) $C_{PT,K}$ responsible for encoding a specific unit of knowledge $K$ preserve their fundamental algorithmic structure $\mathcal{A}_K$, even when the model undergoes subsequent adaptation techniques such as continual pre-training (CPT), supervised fine-tuning (SFT), or reinforcement learning (RL).}
\end{tcolorbox}

This hypothesis is rooted in the observation that pre-trained models establish robust, foundational circuits for core capabilities, which are refined, rather than rebuilt, during downstream adaptation. 
Prior research suggests that these circuits emerge systematically across model scales \cite{circuitevolve, consisCircuit}, implying that subsequent updates leverage existing pathways for efficiency rather than creating redundant mechanisms.

\begin{figure*}[htbp]
    \centering
    \includegraphics[width=\linewidth]{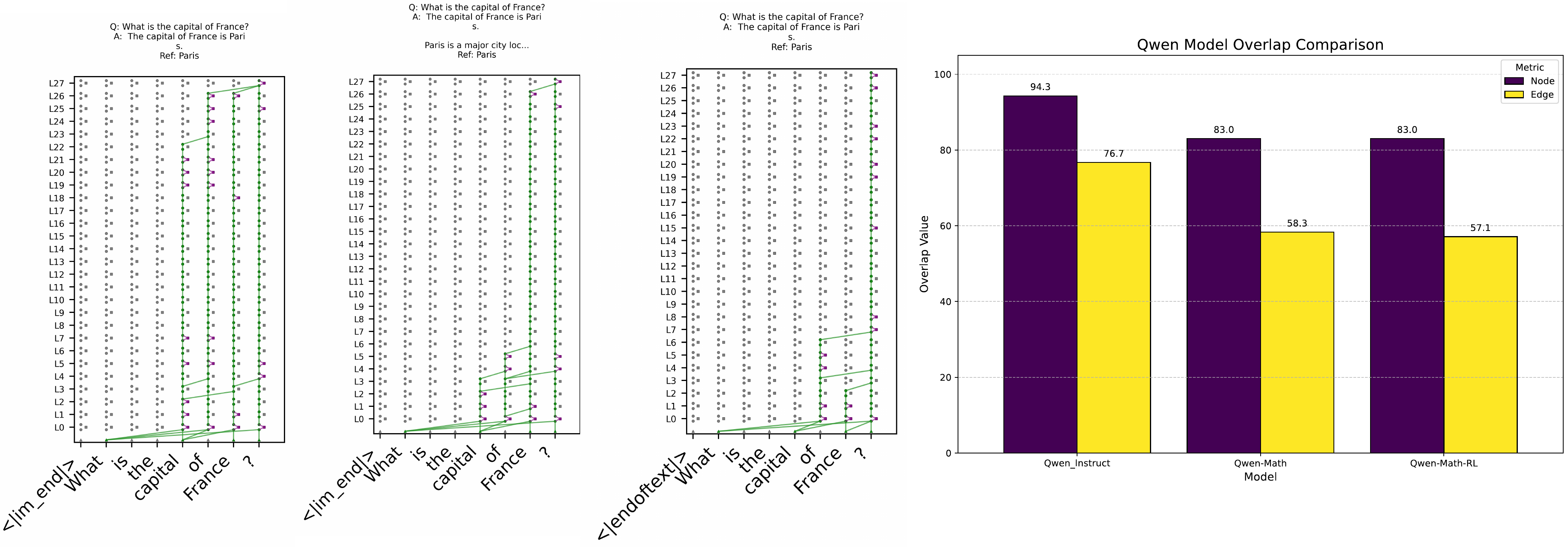}
    \caption{Parameter overlap in knowledge circuits across model variants of Qwen2.5-7B. \textbf{Node overlap} (neurons/attention heads) remains consistently high ($>80\%$), indicating that the physical location of knowledge is stable. \textbf{Edge overlap} (connection weights) varies, reflecting the plasticity required for the model to adapt to new tasks.}
    \label{fig:uniformity}
\end{figure*}

To validate this empirically, we conducted a comparative analysis of knowledge circuits within the Qwen2.5-7B family on the factual data in previous work~\cite{yao2024knowledge}, examining the base model alongside its derivatives: an instruction-tuned variant, a math-specialized continually pre-trained model, and an RL-tuned model. 
We utilized attribution-based circuit discovery techniques \cite{eap-ig} to identify the minimal subgraph of parameters required to recall identical facts across all model versions.
As illustrated in Figure \ref{fig:uniformity}, we observe a distinct dichotomy between node and edge stability:
\begin{itemize}
    \item \textbf{High Node Stability:} The overlap of critical nodes (neurons and attention heads) exceeds 80\% across all variants. This indicates that the \textit{locus} of knowledge storage remains static; the model does not "move" facts to new neurons during training.
    \item \textbf{Variable Edge Stability:} While edge overlap remains high for lighter adaptations like SFT ($\sim$80\%), it decreases to $\sim$53\% for more intensive updates like CPT or RL.
\end{itemize}

This suggests that model evolution preserves the algorithmic essence of knowledge circuits by retaining key nodes while adjusting the edge weights to reroute information flow according to new objectives (e.g., following instructions). 
These findings align with recent work showing that fine-tuning enhances rather than replaces pre-existing circuits \cite{finetunecircuit, circuitlora}. 
Crucially for our work, this affirms that circuit-based edits targeting specific nodes are robust to model evolution, ensuring that knowledge modifications remain effective even as the model continues to learn.

\subsection{Multi-hop Reasoning Circuit}\label{sec:multihop-circuit}
Since our editing objective targets knowledge that must be used compositionally, we first characterize how a model internally executes two-hop reasoning.
Each atomic fact is represented as a triple $(e,r,e')$, where $e$, $r$, and $e'$ denote the head entity, relation, and tail entity, respectively.
A two-hop instance is therefore decomposed into two linked facts, $(e_1,r_1,e_2)$ and $(e_2,r_2,e_3)$.
Here, $e_1$ is the query entity, $e_2$ is the latent bridge entity that connects the two facts, and $e_3$ is the final answer.
Following the latent reasoning setting, the model is prompted with the composed query $(e_1,r_1,r_2,?)$ and is expected to answer $e_3$ without explicitly generating $e_2$.
For example, if the first relation maps a person to a country and the second maps that country to its capital, the natural-language prompt asks for the capital associated with the person's country.
We track two key token positions: $t_1$, the final token of the first-hop sub-prompt, and $t_2$, the final token of the complete two-hop prompt.
These positions allow us to examine whether the bridge entity is first formed at the end of the first hop and then made available where the second-hop answer is decoded.
This setup lets us interpret multi-hop reasoning as a circuit that repeatedly applies a relation-conditioned transformation to an entity representation.
In a successful two-hop case, the model must complete three operations.
First, the representation at $t_1$ should integrate $e_1$ and $r_1$ so that information about $e_2$ becomes recoverable.
Second, the bridge information must be routed from the first-hop context to $t_2$ together with the second relation $r_2$.
Third, the model must combine $e_2$ and $r_2$ at $t_2$ to make $e_3$ linearly decodable from the final hidden state.
Consistent with the linear representation view of relational knowledge~\cite{hernandezlinearity}, this iterative computation can be written as:
\begin{equation}
    F_n(F_{n-1}(e_{n-1}, r_{n-1}), r_n)
\end{equation}
where each application of $F$ maps the current entity-relation pair to the next entity needed by the following hop.

\begin{figure}
    \centering
    \includegraphics[width=\linewidth]{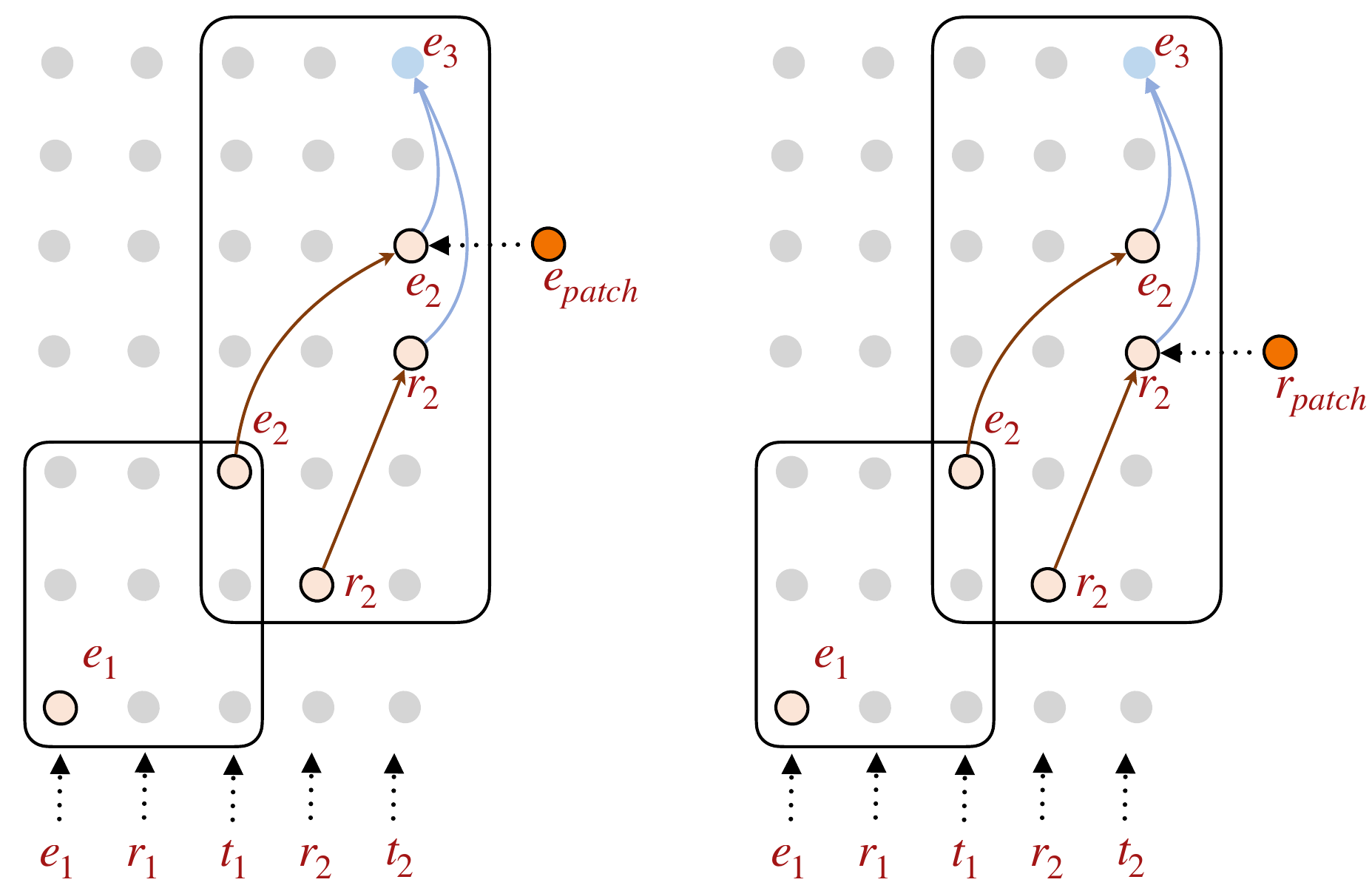}
    \caption{The way we test the function of the second hop. If the model conducts the function at the later layers, changing the representation would change the output of the model.}
    \label{fig:patch}
\end{figure}

\noindent\textbf{Evaluation}
Detection alone does not establish that these variables are used causally, so we further test whether controlled changes to the inferred inputs of $F$ produce corresponding changes in the answer.
As shown in Figure~\ref{fig:patch}, interventions are applied at the last-token position of the second-hop prompt, where the final composition is expected to occur.
We consider two complementary perturbations.
(1) \emph{Entity patching} replaces the hidden representation associated with the bridge entity $e_2$ by an alternative bridge $e_{\mathrm{patch}}$, while keeping the second relation fixed.
If the circuit uses the patched entity as the argument of the second hop, the output should shift toward $F_2(e_{\mathrm{patch}},r_2)$.
For example, given the prompt \emph{`The official currency of the country where the Eiffel Tower is located is'}, we substitute the representation of the bridge entity \emph{`France'}  with \emph{`China'}, expecting the output to change to \emph{`Renminbi'}.
(2) \emph{Relation patching} instead substitutes the representation of $r_2$ with another relation $r_{\mathrm{patch}}$ while preserving the bridge entity.
In that case, a successful intervention should make the model answer according to $F_2(e_2,r_{\mathrm{patch}})$.
For instance, given the same prompt, we substitute the representation of \emph{`official currency'}  with \emph{`capital'}, expecting the output to change to \emph{`Paris'}. 
A successful patching (producing $F_2(e_{patch}, r_2)$ or $F_2(e_2, r_{patch})$) would confirm the model's reliance on these specific representations for reasoning.
We conduct experiments on LLAMA3-8B-Instruct and Qwen2.5-7B-Instruct and employ PatchScope~\cite{patchscope} for targeted activation patching.
We use the \emph{HoppingTooLate} WikiData subset introduced by~\cite{biran-etal-2024-hopping}, which contains 82,021 two-hop queries.
As summarized in Table~\ref{tab:patch}, replacing the relevant variable representation at the second-hop position reliably changes the model's prediction in the intended direction.
The effect is especially strong for entity patching, where both models achieve accuracy above 80\%.
These causal results support the circuit interpretation: multi-hop answering depends on whether the bridge entity and second relation are jointly available at the final composition site.
\begin{table}[t]
\centering
\resizebox{0.45\textwidth}{!}{
\begin{tabular}{ccc}
\toprule
Model & Entity Patch & Relation Patch  \\ \midrule
LLaMA3-8B-Ins. & 85.35 & 56.20  \\ 
Qwen2.5-7B-Ins. & 97.29 & 55.40  \\ \bottomrule
\end{tabular}
}
\caption{Activation Patching Success Rates (\%).}
\label{tab:patch}
\end{table}

\subsection{Why LLM Fails Sometimes for Multi-hop Reasoning?}
Then, we aim to understand why language models sometimes fail at multi-hop reasoning despite successfully answering individual single-hop questions. 
For instance, a model may correctly answer \emph{`the capital of Russia'} with \emph{`Moscow'} and \emph{`the country of citizenship of Fyodor Dostoyevsky'} with \emph{`Russia'}, yet fail to answer the multi-hop question \emph{`the capital of the country of citizenship of Fyodor Dostoyevsky is'} correctly. 
To systematically analyze this issue, we focus on the second hop of reasoning, as the model typically performs well on the first hop.
We categorize the data from the \emph{HoppingTooLate} dataset into three subsets based on the model's behavior:
\begin{itemize}
    \item \textbf{Correct}: The model answers both single-hop questions $(e_1,r_1,e_2)$ and $(e_2,r_2,e_3)$ correctly, as well as the multi-hop question $(e_1,r_1,r_2,?)$.
    \item \textbf{Inconsistent}: The model answers both single-hop questions correctly but fails on the multi-hop question. 
However, we observe that some questions in the \emph{Correct} set share the same 'bridge' entity $e_2$,  even though they originate from distinct subject-relation pairs, that the model answers correctly. $(e_1',r_1',r_2,?)$. 
This suggests that while the model can leverage knowledge in some contexts, it fails to generalize, indicating reasoning gaps rather than missing knowledge.
    \item 
\textbf{Incorrect}: The model answers both single-hop questions correctly but fails on the multi-hop question in all contexts $(e_1',r_1',e_2)$. 
This implies a complete failure to employ the knowledge for multi-hop reasoning.
To investigate these failure modes, we check whether the models construct the reasoning circuit by monitoring key variables ($e_1$, $e_2$, and $r_2$) at critical positions ($t_1$ and $t_2$) across the model's layers using the PatchScope as \cite{biran-etal-2024-hopping} did.
\end{itemize}
\begin{table}[t]
\centering
\resizebox{0.5\textwidth}{!}{
\begin{tabular}{cccccccc}
\toprule
\multirow{2}{*}{Model} & \multirow{2}{*}{Metric} & \multicolumn{2}{c}{Correct} & \multicolumn{2}{c}{Inconsistent} & \multicolumn{2}{c}{Incorrect} \\
& & Cases & Layer & Cases & Layer & Cases & Layer \\ \hline
\multirow{4}{*}{LLAMA3}& $e_2$ from $t_1$ & 63.1\% & 6.3 & 75.2\% & 6.0 & 48.7\% & 8.2  \\
 & $e_2$ from $t_2$ & 67.8\% & 13.2 & 59.8\% & 9.8 & 17.7\% & 21.1  \\
 & $r_2$ from $t_2$ & 66.9\% & 14.0 & 49.0\% & 13.8 & 28.1\% & 13.7  \\
 & $e_3$ from $t_2$ & 56.5\% & 18.8 & 22.7\% & 20.7 & 18.3\% & 18.0  \\ \midrule
\multirow{4}{*}{Qwen2.5} & $e_2$ from $t_1$ & 71.2\% & 4.3 & 74.1\% & 4.7 & 46.7\% & 5.1  \\
 & $e_2$ from $t_2$ & 52.9\% & 7.9 & 63.7\% & 9.5 & 18.9\% & 13.5  \\
 & $r_2$ from $t_2$ & 75.8\% & 8.1 & 75.2 \% & 10.4 & 44.8\% & 9.7  \\
 & $e_3$ from $t_2$ & 71.2\% & 16.4 & 39.4\% & 17.4 & 25.2\% & 11.4  \\ 
\bottomrule
\end{tabular}
}
\caption{The results of LLAMA3-8B-Instruct (32 layers) and Qwen2.5-7B-Instruct (28 layers). Cases are the percentage of data we can detect the information, and Layer is the mean of the earliest layer where the required information is detected.}
\label{tab:layer}
\end{table}
Our analysis reveals several interesting patterns, extending beyond the `hopping too late' problem identified by \cite{biran-etal-2024-hopping}.
We list the results in Table~\ref{tab:layer}.
For the \emph{correct} subset, we observe strong evidence of the reasoning circuit functioning as expected:
a large portion of $e_2$ is detected at both $t_1$ ($e_2$ from $t_1$) and $t_2$ ($e_2$ from $t_2$) in both LLAMA3 and Qwen2.5 models.
The model correctly uses the $r_2$ and $e_2$ information at $t_2$ to produce the final answer $e_3$.
Contrastingly, in the \emph{Incosistent} subsets, we can find that despite detecting $e_2$ and $r_2$ at $t_2$, the model often fails to produce the correct $e_3$ answer ($e_3$ from $t_2$: only 22.7\% in LLAMA3 and 39.4\% in Qwen2.5 of cases we can detect at $t_2$).
We hypothesize that the $e_2$ information, though present, may be insufficient to trigger the second-hop reasoning circuit, leading to the failure to execute the function $F(e_2, r_2)$ effectively.
What's more, in the \emph{Incorrect} subsets, we can find that the needed $e_2$ information is rarely detected at the $t_2$ position ($e_2$ from $t_2$: Only 17.7\% in LLAMA3 and 18.9\% in Qwen2.5).
Even when $e_2$ is detected, it typically emerges in much later layers (layer 21 in LLAMA3 and layer 13.5 in Qwen2.5), making it too late to be effectively utilized for the second-hop computation, aligned with \cite{biran-etal-2024-hopping}'s findings.
We conjecture the model fails to propagate $e_2$ to the $t_2$ position, resulting in the variable $e_2$ missing for conducting the $F(e_2,r_2)$ function. 

\begin{figure}
    \centering
    \includegraphics[width=0.65\linewidth]{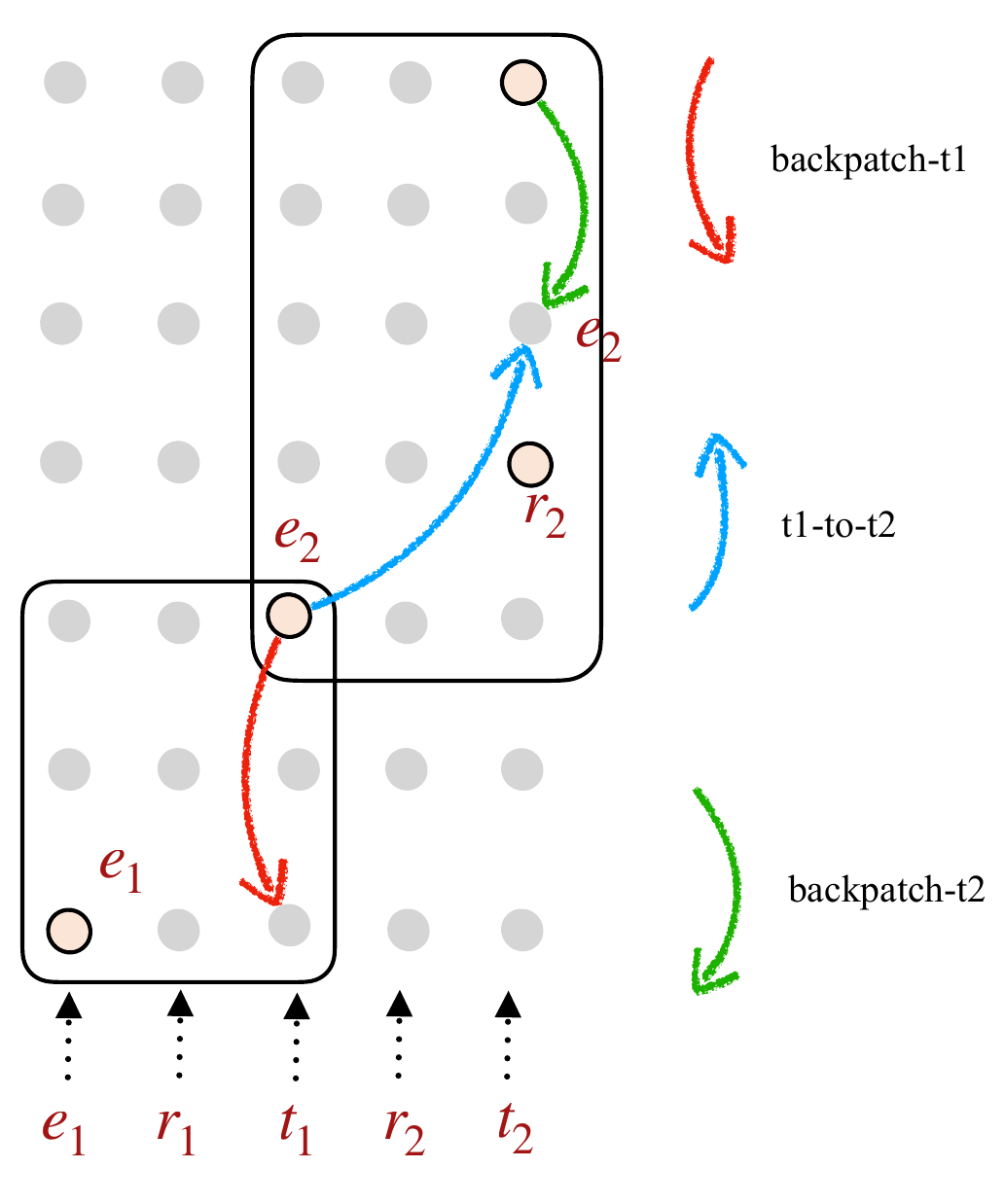}
    \caption{The way we conduct the backpatch and $e_1$ to $e_2$. We substitute the hidden representations from the source position to the target position.}
    \label{fig:patch_type}
\end{figure}

\begin{figure}
    \centering
    \includegraphics[width=0.9\linewidth]{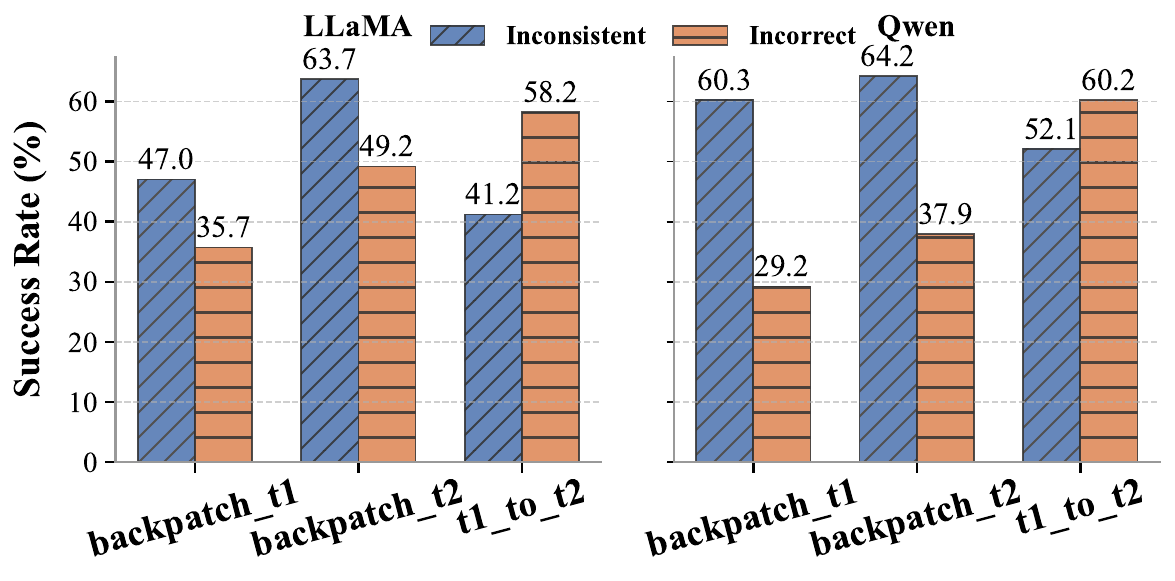}
    \caption{Results of the intervention on the failure cases in multi-hop reasoning of LLAMA3 and Qwen2.5.}
    \label{fig:enhance}
\end{figure}

\noindent{\textbf{Evaluation}}
To test our hypothesis, we conduct interventions to enhance the information at the detected layers to see if we can improve the model's performance in these failure cases.
We test three ways: back-patching the $t_1$ and $t_2$ position as~\cite{biran-etal-2024-hopping} did, which would enhance the information at the position, and cross-position patching the information from $t_1$ to the $t_2$ position, which explicitly propagates the information from $t_1$ to $t_2$ (details in Figure~\ref{fig:patch_type}).
From the results in Figure~\ref{fig:enhance}, we can find a high success rate for all the inconsistent and incorrect cases, but they demonstrate different paradigms.
For the inconsistent cases, back-patching would lead to better performance, while for the incorrect cases, patching knowledge from the $t_1$ to $t_2$ usually shows better outcomes. 
This proves our previous hypothesis that for the incorrect cases, due to the 
\textbf{propagation failure}, the model fails to move the $e_2$ to $t_2$ position, and manual routing via cross-patching can mitigate the issue.
Meanwhile, for inconsistent cases, amplification via back-patching compensates the \textbf{weak signal} when valid $e_2$ representations reach $t_2$ but lack sufficient magnitude for subsequent reasoning. \looseness=-1
These findings reveal that multi-hop failure is not merely an output-level error, but a circuit-level misalignment: the bridge entity must be produced, routed to the final composition site, and amplified enough to trigger the second-hop computation. This observation directly motivates our study of knowledge editing. 
If an editing method only changes the model's direct factual response but does not ensure that the updated fact enters this multi-hop circuit at the correct stage, the edit may remain invisible to downstream reasoning. We therefore next revisit knowledge editing through the same circuit lens.

\section{Method}
\label{sec:method}

\subsection{Rethinking Knowledge Editing from a Circuit View}
\label{sec:edit}

In this section, we revisit existing knowledge editing methods from the perspective of reasoning circuits.
Most existing editing methods apply a fixed and locally triggered intervention.
Such an intervention is often sufficient for single-hop queries, where the edited subject and relation are explicitly present in the prompt.
In multi-hop reasoning, however, the entity that should trigger the edit may appear only after an earlier computation has been completed.
This creates a mismatch between the location of the edit and the temporal flow of the reasoning circuit.

\noindent\textbf{Editing as gated residual patching.}
Most parameter-modifying editing methods update a fact $(e,r,o \rightarrow o')$ by changing the behavior of Feed-Forward Networks (FFNs), following the observation that FFNs can behave as key-value memories~\cite{geva2020transformer}.
Although these methods differ in implementation, they can be organized by the depth at which the intervention is applied.
Early-layer methods, such as ROME~\cite{rome} and MEMIT~\cite{mengmass}, modify FFN parameters in early or middle layers to alter factual recall before it is fully completed.
Late-layer methods, such as WISE~\cite{wang2024wise} and T-Patcher~\cite{tpatcher}, introduce additional corrections near the final prediction layers and therefore operate closer to output decoding.

Despite this difference, both paradigms can be viewed as instances of a unified \textit{gated residual patching} mechanism. 
Let the original FFN output be
\begin{equation}
    \mathrm{FFN}(\mathbf{x}) = \boldsymbol{W}\mathbf{x}.
\end{equation}
After editing, the FFN output can be written as
\begin{equation}
    \mathrm{FFN}'(\mathbf{x}) =
    \underbrace{\boldsymbol{W}\mathbf{x}}_{\text{original computation}}
    +
    \underbrace{\mathcal{G}(\mathbf{x}) \cdot \boldsymbol{\delta}(\mathbf{x})}_{\text{edit patch}},
\end{equation}
where $\boldsymbol{\delta}(\mathbf{x})$ denotes the edit-induced perturbation, and $\mathcal{G}(\mathbf{x})$ is an implicit or explicit gating function that determines whether the edit should be activated:
\begin{equation}
    \mathcal{G}(\mathbf{x}) =
    \begin{cases}
    1, & \text{if } \mathbf{x} \approx \boldsymbol{e}_{\mathrm{in}}, \\
    0, & \text{otherwise}.
    \end{cases}
\end{equation}
Here, $\boldsymbol{e}_{\mathrm{in}}$ denotes the local representation pattern associated with the target edit.

For ROME-style methods, the perturbation is obtained by solving a constrained least-squares problem that maps a target key $k_*$ to a new value $v_*$, producing an updated matrix $\hat{\boldsymbol{W}}$.
In this case, the perturbation can be written as
$\boldsymbol{\delta}(\mathbf{x}) = \boldsymbol{\Delta}\mathbf{x}$, where
$\boldsymbol{\Delta} = \hat{\boldsymbol{W}} - \boldsymbol{W}$.
For WISE-style methods, the edit is implemented by introducing an additional memory or parameter matrix $\boldsymbol{W}'$ for the target context, giving
$\boldsymbol{\delta}(\mathbf{x}) = (\boldsymbol{W}'-\boldsymbol{W})\mathbf{x}$.
Thus, early-layer and late-layer edits intervene at different depths, but they share the same underlying assumption: the edited knowledge can be activated by matching a local representation at a fixed stage of computation.

\noindent\textbf{Why local patches fail in multi-hop reasoning.}
This assumption becomes problematic in multi-hop reasoning. 
Unlike single-hop factual recall, a two-hop query requires the model to perform a sequence of dependent computations. 
Given a query involving two relations $(r_1,r_2)$, the model must first infer the bridge entity
\begin{equation}
    e_2 = F_1(\langle e_1,r_1\rangle),
\end{equation}
and then use this intermediate result to answer the second-hop query:
\begin{equation}
    e_3 = F_2(\langle e_2,r_2\rangle).
\end{equation}
From the circuit perspective, this process requires at least three stages: first, the model extracts and composes the information needed to identify $e_2$; second, the representation of $e_2$ must be propagated to the final prediction position; third, the model combines $e_2$ with $r_2$ to compute the final answer $e_3$.

Therefore, the success of an edit depends not only on whether the edited fact is stored in the model, but also on whether the updated information is injected into the correct stage of this reasoning circuit. 
A static edit location can easily become misaligned with the dynamic flow of information.

\noindent\textbf{First-hop edits require early integration.}
Consider first the case where the edited fact is the first-hop fact,
$(e_1,r_1,e_2 \rightarrow e_2')$.
Late-layer editing methods, such as WISE-style approaches, apply the correction near the final prediction layers. 
This can work for direct single-hop queries, because the model only needs to output the edited object $e_2'$ at the end of the computation.
However, in a multi-hop query, the first-hop result is not merely the final answer. 
Instead, it must serve as an intermediate variable that is passed forward and used by the second-hop reasoning circuit.
If the edit is only applied in late layers, the earlier layers still compute and propagate the original bridge entity $e_2$.
As a result, the downstream circuit receives the stale intermediate representation and continues to perform the second-hop computation based on $e_2$ rather than $e_2'$.
In this case, the edit may be visible in direct recall, but it is not integrated into the internal reasoning trajectory.
The late-layer patch corrects the output too late to influence the intermediate state required by multi-hop reasoning.

\noindent\textbf{Second-hop edits require late activation.}
Now suppose the edited fact is the second-hop association $(e_2,r_2,e_3 \rightarrow e_3')$.
Early-layer edits can work for direct queries where $e_2$ is explicitly provided in the input, because the edited key can be matched before factual recall is completed.
In a two-hop query, however, $e_2$ is not present in the original prompt.
It emerges only after the first-hop computation has produced a bridge representation.
By the time this representation becomes available, the computation may have already passed through the early layers where the edit was inserted.
The gating condition $\mathcal{G}(\mathbf{x})$ is therefore not activated at the intended intervention site, and the model falls back to the original second-hop knowledge.
This explains why early-layer editing can succeed on direct second-hop queries but fail when the same fact must be used inside a reasoning chain.



\noindent\textbf{Empirical evidence.}
We further validate this circuit-level explanation by editing different positions in multi-hop questions.
As shown in Table~\ref{tab:performance}, WISE performs substantially better when editing the second-hop fact than when editing the first-hop fact.
This is consistent with our analysis: late-layer patches are closer to the final prediction stage and are therefore more suitable for output-level correction, but they are less effective when the edited knowledge must be used as an intermediate bridge.

In contrast, ROME exhibits the opposite tendency.
It performs relatively better when editing the first-hop fact, but its performance drops when the edited fact is required in the second hop.
This reflects the limitation of early-layer editing: if the bridge entity is not available at the edited layers, the edit cannot be properly triggered.

\begin{table}[ht]
\centering
\resizebox{0.5\textwidth}{!}{
\begin{tabular}{lcccc}
\toprule
\multirow{2}{*}{\textbf{Edit Method}} 
& \multicolumn{2}{c}{\textbf{LLaMA3-8B}} 
& \multicolumn{2}{c}{\textbf{Qwen2.5-7B}} \\
\cmidrule(lr){2-3} \cmidrule(lr){4-5}
& First\_hop & Second\_hop & First\_hop & Second\_hop \\
\midrule
ROME & \textbf{16.66} & 7.81 & \textbf{10.57} & 8.33 \\
WISE & 49.85 & \textbf{67.36} & 8.33 & \textbf{33.59} \\
\bottomrule
\end{tabular}
}
\caption{Performance comparison of edit methods when the edited fact appears at different positions in multi-hop reasoning.}
\label{tab:performance}
\end{table}

These results suggest that the weakness of existing knowledge editing methods is not merely caused by imperfect localization or insufficient parameter updates.
Rather, the deeper issue is that current methods treat knowledge as a static association located at a fixed layer, whereas reasoning requires knowledge to be dynamically routed across layers and token positions.
Recent studies have also questioned whether the physical storage location of a fact necessarily corresponds to the optimal editing site~\cite{chang2024localization,hase2024does}.
Our circuit-level analysis provides a mechanistic explanation for this observation:
\textit{knowledge in LLMs should not be viewed only as static memory, but as a dynamic computational flow}.
An effective editing method for multi-hop reasoning must therefore ensure that updated knowledge is not only stored, but also injected into the appropriate stage of the reasoning circuit and propagated to downstream computations.

\subsection{Circuit-guided Knowledge Editing}\label{sec:cake+} 
Motivated by the above analysis, we propose \OurMethod, a circuit-guided editing framework for continual multi-hop knowledge updates.
The design goal is to make the edited knowledge available at the correct reasoning stage.
For a first-hop edit, the updated bridge entity should be computed and propagated to the later prediction position.
For a second-hop edit, the updated mapping should remain activatable after the bridge entity emerges.
Accordingly, \OurMethod~contains three components: circuit-aware data construction, circuit-aware parameter selection, and circuit-constrained editing.

\noindent\textbf{Circuit-Aware Data Construction}
For each edited fact $k$, we construct training contexts that teach the model not only to recall the new association, but also to use it inside the reasoning circuit.
The data contains two types of supervision.
\textbf{Original narratives} directly express the updated fact.
For example, when updating $k$: (PersonX, citizen\_country, Switzerland $\rightarrow$ Japan), we use statements such as \emph{`PersonX is a citizen of Japan'} and generate several paraphrases.
These samples provide a direct learning signal for the edited association.
\textbf{Circuit-aware tasks} place the same edited fact in controlled reasoning contexts.
They are designed to address the two failure modes discussed in Section~\ref{sec:edit}: weak activation of second-hop edits and failure to propagate first-hop edits.
To avoid adding unrelated world knowledge and to test compositional generalization, we introduce ad-hoc attributes such as colors, pages, or other synthetic identifiers, following the spirit of prior work on co-occurrence-based evaluation~\cite{zhang2024cooccurrence}.
The tasks fall into two categories.
\textbf{Late-layer knowledge integration} encourages the edited fact to be activated after the prompt has selected the relevant entity through an auxiliary attribute.
For the same citizenship update, a seed prompt is:
\emph{`Suppose \{random\_entity\_1\} wears red clothes,
\{random\_entity\_2\} wears blue clothes,
and \{PersonX\} wears green clothes.
The country of citizenship of the person in green is:'}
The expected answer is `Japan', so the model must first resolve the synthetic attribute and then apply the edited fact.
This strengthens the late activation needed when the edited subject is not given in the most direct form.
\textbf{Reasoning circuit enhancement} requires the edited fact to serve as an intermediate variable for a subsequent computation.
For example:
\emph{`In a book about countries, Japan is mentioned on page 6 of the book,
while China is mentioned on page 72.
On which page of the book is the country of citizenship of the \{PersonX\} shown?'}
Here, the model must first recall the updated citizenship, Japan, and then map it to the page number 6.
This supervision encourages the updated bridge information to be propagated to downstream reasoning steps.

\begin{algorithm}[h]
\caption{CaKE+: Continual Editing with Circuit-Constrained Updates}
\label{alg:cake+}
\begin{algorithmic}[1]
\REQUIRE Initial model $M_{\theta^{(0)}}$, edit batches $\mathcal{B}=\{b_1,b_2,\ldots,b_n\}$
\STATE $M_{\theta} \leftarrow M_{\theta^{(0)}}$

\STATE \textbf{Phase 1: Circuit-Aware Data Construction}
\FOR{each batch $b \in \mathcal{B}$}
  \STATE Initialize $\mathcal{D}_{\text{edit}}(b) \leftarrow \emptyset$
  \FOR{each knowledge fact $k \in b$}
  \STATE $\mathcal{D}_{\text{edit}}(b) \leftarrow \mathcal{D}_{\text{edit}}(b) \cup \text{Narrative}(k)$
  \STATE $\mathcal{D}_{\text{edit}}(b) \leftarrow \mathcal{D}_{\text{edit}}(b) \cup \text{LateLayerTask}(k)$
  \STATE $\mathcal{D}_{\text{edit}}(b) \leftarrow \mathcal{D}_{\text{edit}}(b) \cup \text{ReasoningTask}(k)$
  \ENDFOR
\ENDFOR

\STATE \textbf{Phase 2: Circuit-Guided Knowledge Editing}
\FOR{each batch $b \in \mathcal{B}$}
    \STATE $\theta_0 \leftarrow \theta$ and compute the pre-edit circuit $C_{before}$
    \STATE Probe-update a copy of $M_{\theta_0}$ on $\mathcal{D}_{\text{edit}}(b)$ and compute $C_{after}$
    \STATE Compute edge differences $\Delta_e$ between $C_{before}$ and $C_{after}$
    \STATE Aggregate $\Delta_e$ and select critical components $\Theta_{\text{update}}$
    \STATE Update only $\Theta_{\text{update}}$ with LoRA using Eq.~\ref{eq:loss}
    \STATE Merge LoRA deltas: $\theta \leftarrow \theta_0 + \Delta\Theta_{\text{LoRA}}$
\ENDFOR

\ENSURE Updated model $M^*$
\end{algorithmic}
\end{algorithm}
\noindent\textbf{Circuit-aware Parameter Selection}
After building this circuit-aware data for the model to learn, we need to decide how to update the corresponding circuit in the model for this specific knowledge.
The original conference version simply updates all the components using LoRA, but it would lead to forgetting other knowledge.
For recognizing the circuit for the target knowledge, we apply the Integrated-Gradient method.
Given an edge $e=(u,v)\in{E}$ between nodes $u\in{N}$ and $v\in{N}$ with clean and corrupted activations $z_u$ and $z'_u$, EAP-IG scores the importance of $e$ as:
\begin{equation}
    S(e)=\left(z_u^{\prime}-z_u\right) \frac{1}{m} \sum_{k=1}^m \frac{\partial L\left(z^{\prime}+\frac{k}{m}\left(z-z^{\prime}\right)\right)}{\partial z_v}
    \label{eq:eap-ig}
\end{equation}
where $z$ refers to a sequence of token embeddings for one input, $z'$ refers to the token embeddings of the distinct, baseline input, and $m$ refers to the number of integrated gradient steps; we set $m=5$ as suggested by \cite{eap-ig}.
However, after get the circuit, for updating the edges in the circuit is not as easy as those identified circuit edges is virtual edges compared to the original model's computing.
To better control these edges change, we select the important nodes by a two-stage filtering.
For the target knowledge, we first use LoRA to tune the model under 2-3 epochs and compute the circuit after several steps of adjusting $C_{after}$.
We then compare the $C_{after}$ and the original one $C_{before}$ to see which layer changes most.
We then select the nodes that connect these critical edges $C_{critic}$ to update, as these nodes would influence these important edges.
In this way, we can bypass direct edge manipulation by instead targeting structural pivot points whose modification propagates changes through the most sensitive subcircuits.

\noindent\textbf{Circuit-Constraint Edit}
Computing a circuit for every single fact is time-consuming and unnecessary. 
Hence, to enable scalable continual editing, we process knowledge batches $\mathcal{B} = \{(x_i, y_i)\}_{i=1}^B$ and identify a shared critical layer set $\mathcal{L}_{\text{crit}}(\mathcal{B})$ using the above procedure. 
Editing proceeds via constrained fine-tuning:
The loss function combines supervised adaptation with behavioral preservation:
\begin{equation}
\begin{aligned}
\mathcal{L} &= \mathcal{L}_{\text{task}} + \lambda\mathcal{L}_{\text{KL}} \\
&= \mathbb{E}_{(x,y)\in\mathcal{B}}\left[ -\log p_\theta(y \mid x) \right] \\
&\quad + \lambda \mathbb{E}_{x\sim\mathcal{D}}\left[ \mathrm{KL}\left(p_{\theta_0}( \cdot \mid x) \,\|\, p_\theta(\cdot \mid x)\right) \right]
\end{aligned}
\label{eq:loss}
\end{equation}
where $\mathcal{L}_{\text{task}}$ is cross-entropy on answer tokens, $\mathcal{L}_{\text{KL}}$ penalizes deviation on the base model and the updated new model to make sure the model not overfit, and $\lambda$ controls preservation strength. 
Optimization is restricted to $\Theta_{\text{update}}$ using LoRA (rank $r=8$), with updates merged as $\theta \leftarrow \theta_0 + \Delta\Theta_{\text{LoRA}}$ after convergence.

We show the whole procedure of CakE+ in Algorithm~\ref{alg:cake+}.

\begin{table*}[t]
\caption{Results on three datasets across three models, and bold values indicate the best results. 
\textit{Eff.} denotes \textit{Efficacy}, \textit{Gen.} denotes \textit{Generalization}, \textbf{Por.} denotes Portability and \textit{Loc.} denotes \textit{Locality}.
$\Delta$ indicates the performance difference between \OurMethod\ and the previous best method.
}
\centering
\small
\renewcommand{\arraystretch}{1.2}
\resizebox{0.9\textwidth}{!}{%
\begin{tabular}{l|cccc|cc|cccc}
\toprule[1.5pt]
\multirow{2}{*}{\raisebox{-0.5ex}{\textbf{Method}}}
 & \multicolumn{4}{c|}{\textbf{HalluEditBench}} & \multicolumn{2}{c|}{\textbf{MQuAKE-T}} & \multicolumn{4}{c}{\textbf{WikiBigEdit}} \\
\cmidrule(lr){2-5} \cmidrule(lr){6-7} \cmidrule(lr){8-11}
& \textbf{Eff.} & \textbf{Gen.} & \textbf{Por.} & \textbf{Loc.} & \textbf{Eff.} & \textbf{Por.}  & \textbf{Eff.}& \textbf{Loc.} & \textbf{Gen.} & \textbf{Por.} \\
\midrule

\multicolumn{10}{c}{\textbf{LLaMA-3-8B-Instruct}} \\
\midrule
Original Model & {0.10} & {13.60} & {17.64} & {72.10} & {68.80} & {11.30} &  {16.60} & {10.70} & {15.15} & {15.00}  \\ \midrule
WISE & {1.20} & {2.00} & {0.96} & {0.00} & {5.15} & {2.80} & {5.80} & {2.60} & {5.00}  & {8.80} \\
LoRA & {25.70} & {22.40} & {9.56} & {11.60} & {77.60} & \underline{56.50} & {38.00} & {5.30} & {31.40} & {10.40} \\
RECT & {0.10} & {0.00} & {0.00} & {0.00} & {4.50} & {0.00} & {3.20} & {0.00} & {1.45} & {0.00} \\
AlphaEdit & {0.00} & {0.00} & {0.00} & {0.00} & \textbf{95.90} & {25.10}  & {5.60} & {0.20} &{5.50} & {0.60}\\
\textsc{UltraEdit} & \underline{47.40} & \underline{35.20} & \underline{13.28} & \textbf{35.80} & {74.60} & {39.60} & \underline{48.30} & \underline{6.90} & \underline{41.80} & {13.50} \\
\textsc{CaKE} & {0.00} & {0.00} & {0.00} & {0.00} & {85.75} & {36.80} & {45.40} & {4.80} & {33.90} & \underline{17.00} \\
\OurMethod &
\textbf{75.00} & \textbf{70.50} & \textbf{19.20} & \underline{33.30} & \underline{89.05} & \textbf{63.70} & \textbf{72.10} & \textbf{7.10} & \textbf{58.95} & \textbf{17.40}\\
\rowcolor{softblue}
\textit{($\Delta$)} & \textit{+27.6} & \textit{+25.3} & \textit{+5.92} & \textit{-2.5} & \textit{-6.85} & \textit{+7.20} & \textit{+23.8} & \textit{+0.20} & \textit{+17.1} & \textit{+0.40} \\
\midrule[1pt]
\multicolumn{10}{c}{\textbf{Qwen2.5-7B-Instruct}} \\
\midrule
Original Model & {5.30} & {9.40} & {13.78} & {24.40} & {60.80}  &{8.50}& {13.00} & {8.50} & {10.60} & {11.20}  \\ \midrule
WISE & {1.00} & {2.30} &{2.42} & {0.10} & {13.95} & {2.70} & {4.00} & {0.90} & {2.90}  & {3.00} \\
LoRA & {23.70} & {22.80} & {8.60} & {0.00} & {89.25} & {64.20} & {26.90} & {3.60} & {20.65} & \underline{14.30} \\
RECT & {9.70} & {6.80} & {0.22} & {0.00} & {56.83} & {3.80} & {7.90} & {0.30} & {5.95} & {0.20} \\
AlphaEdit & \underline{45.40} & \underline{38.35} & {13.00} & \textbf{3.50} & {68.45} & {12.30} & \underline{47.80}  & {4.50} & \underline{38.05} &{14.00} \\
\textsc{UltraEdit} & {15.00} & {17.30} & \underline{13.70} & {0.00} & {64.85} &{10.00} & {31.10} & \textbf{8.10} & {25.00} & {13.20} \\
\textsc{CaKE} &  {18.10} & {18.80} & {7.58} & {1.40} & \underline{89.50} & \underline{66.00} & 27.40 & {3.60} & 20.10 & 10.90 \\

\OurMethod & 
\textbf{51.80} & \textbf{47.20} & \textbf{17.88}  & \underline{2.30} & \textbf{91.30} & \textbf{66.40} & \textbf{53.60} & \underline{6.80} & \textbf{42.70} & \textbf{20.10}\\
\rowcolor{softblue}
\textit{($\Delta$)} & \textit{+6.40} & \textit{+8.85} & \textit{+4.18} & \textit{-1.2} & \textit{+2.05} & \textit{+2.20} & \textit{+5.80} & \textit{-1.30} & \textit{+4.65} & \textit{+5.80}\\
\bottomrule[1.5pt]
\end{tabular}
}

\label{tab:main}

\vspace{-10pt}
\end{table*}

\section{Experiments and Analysis}
\label{sec:exp}
\subsection{Datasets and Evaluation Metrics}
\label{sec:datasets}
\noindent\textbf{Evaluation Datasets.}
While early works primarily focused on single-hop atomic facts (e.g., ZsRE, COUNTERFACT), recent findings suggest these benchmarks fail to capture the complexity of knowledge acquisition in modern LLMs. Consequently, we shift our focus to multi-hop and realistic knowledge editing scenarios, which require the model to not only memorize edits but also reason over them. We utilize three distinct datasets:
MQuAKE-T~\cite{mquake}, WikibigEdit~\cite{wikibigedit} and HalluEditBench~\cite{halluedit}.

MQuAKE-T is a multi-hop benchmark designed to assess whether an edited model can correctly answer questions that require reasoning chains involving the edited knowledge. This dataset evaluates the `ripple effect' of counterfactual edits (e.g., if X is edited to Y, does the model infer consequences of Y?).
WikibigEdit is a realistic editing benchmark focused on correcting outdated information. Unlike counterfactual setups, this tests the practical utility of editing for knowledge maintenance.
HalluEditBench is specifically constructed to rectify hallucinations. This is critical for evaluating whether editing methods can suppress intrinsic model errors rather than just implanting new facts.

\noindent\textbf{Evaluation Metrics.}
Following standard evaluation~\cite{yao2023editing}, we measure performance across three primary dimensions: \textit{Reliability}, \textit{Generality}, and \textit{Locality}.
Previous works~\cite{ultraedit,rome,wang2024wise} that rely on token-level probability metrics (e.g., probability of the target token), recent evidence~\cite{editmirage} demonstrates that these metrics often diverge significantly from actual generation quality and tend to overestimate real-world performance.
Therefore, we adopt \textbf{Generation-based Exact Match (EM)} as our primary metric. 
We instruct the model to generate a full response and verify if the target answer appears in the output.
The metrics are specifically defined as follows:
\begin{itemize}
    \item \textbf{Efficacy (Reliability):} The edit success rate. It measures the percentage of cases where the model generates the target answer given the specific prompt. 
    \item \textbf{Generality:} The model's ability to generalize the edit to semantically equivalent inputs. We measure whether the model provides the correct target answer given paraphrased prompts or distinct persona-based variations. 
    \item \textbf{Portability:} The model's ability to apply the edited knowledge to reasoning chains, such as whether the model can correctly answer meaningful multi-hop or follow-up questions derived from the edited fact.
    \item \textbf{Locality (Specificity):} The preservation of pre-existing knowledge. We test on a set of unrelated inputs and measure the retention rate of the original ground-truth answers to ensure the edit does not cause catastrophic forgetting or side effects.
\end{itemize}
Due to the distinct nature of our benchmarks, we adapt the metrics as follows:
For \textbf{MQuAKE-T}, as the original dataset focuses on reasoning chains rather than unrelated facts, we do not report Locality. 
Instead, we compute \textit{Efficacy} on the single-hop questions and \textit{Portability} on the multi-hop reasoning chains to measure how well the edited knowledge propagates.
For \textbf{WikibigEdit}, we specifically utilize its "persona" subsets to strictly evaluate \textit{Generality}, testing whether the model maintains consistency across different narrative styles. \looseness=-1
\subsection{Implementation Details}
\label{sec:imple_details}
\noindent\textbf{Models and Environment.}
We conduct our experiments on two representative instruction-tuned Large Language Models: \textbf{Qwen-2.5-7B-Instruct} and \textbf{LLaMA3-8B-Instruct}.
These models are selected for their strong reasoning capabilities and wide adoption in real-world applications.
All experiments, encompassing both the circuit discovery and the knowledge editing phases, are performed on a single NVIDIA A800 (80GB) GPU.

\noindent\textbf{Hyperparameters and Training.}
We implement the model updates using Low-Rank Adaptation (LoRA) to ensure parameter efficiency.
The LoRA configuration is set as follows: rank $r=[ 8 \text{ or } 16]$, alpha $\alpha=[32]$, and dropout $p=0.05$.
We use the AdamW optimizer with a learning rate of $1 \times 10^{-5}$.
The editing process is conducted for 30 epochs per instance to ensure the robust injection of knowledge.

\noindent\textbf{Baselines.}
We compare our method with previous model editing methods including, WISE~\cite{wang2024wise}, RECT~\cite{ifmet}, \textsc{UltraEdit}~\cite{ultraedit}, AlphaEdit~\cite{AlphaEdit}.
Here, WISE focuses on the later layers of the model and adopts an additional copy of memory to store the new knowledge.
RECT and AlphaEdit are based on MEMIT~\cite{mengmass} and focus on the early layers in the model.
UltraEdit also edits the later layers but does not use the gradient to update the model.
We also compare the basic LoRA method in the model to show the advantage of circuit-guided editing.

\noindent\textbf{Data Generation.}
We employ Gemini2.5-pro to generate templates for each relation in the benchmarks. 
Specifically, we create 2 distinct samples per category for each edited fact, which our experiments show are sufficient to enable effective reasoning with the updated knowledge. 
We then generate the data using the following prompt:
\begin{tcolorbox}[mybox, title={Prompt for Constructing the circuit-aware data}]
Here are some question templates for the specific relation.
As you can see, the question uses the knowledge in the input to conduct reasoning in different hops for multi-hop reasoning. Please generate 3 different questions that share the same features as the template. Please return a Python JSON file.
\{$\mathcal{T}$\} Here is the input question:
\end{tcolorbox}
We do not ask the model to strictly follow the expression of the template.
This minimal data requirement demonstrates the efficiency of our approach in adapting models to new information.

\subsection{Main Results}\label{sec:main-result}
In this section, we evaluate \OurMethod~against current methods across three multi-hop and realistic editing benchmarks under the continual editing setting and show results in \tabref{tab:main}.

First, utilizing the rigorous \textit{Generation-based Exact Match} metric, we observe that traditional strong baselines (e.g., ROME, MEMIT-based methods like RECT) perform poorly compared to their reported results in original papers. 
This aligns with recent findings~\cite{editmirage} that ``teacher-forcing'' token-probability metrics often overestimate editing success. For instance, on HalluEditBench (LLaMA-3), RECT and AlphaEdit achieve near-zero efficacy ($0.10\%$ and $0.00\%$) when forced to generate full answers, despite likely having high token probabilities. This highlights the necessity of our generation-based evaluation for practical usability.

Comparing our previous conference version, \textbf{CaKE+} consistently outperforms the standard CaKE implementation. As shown in Table~\ref{tab:main}, the performance gap is particularly evident in the \textit{Portability} metric (multi-hop reasoning). For example, on the HalluEditBench (LLaMA-3), CaKE+ improves upon CaKE by over $19\%$ in Portability ($0.00 \to 19.20$). 
We attribute this to the fact that standard CaKE, when subjected to sequential editing, suffers from gradient conflict or capacity saturation after repeated updates, whereas CaKE+ effectively mitigates this degradation by introducing the circuit-critical components.
\begin{table}[t]
\centering
\resizebox{0.45\textwidth}{!}{
\begin{tabular}{ccccc}
\toprule
 & \textbf{CSQA} & \textbf{BBH} & \textbf{MMLU} & \textbf{GSM8k}  \\ \midrule
\textit{LLaMA3-8B-Ins} & 76.09 & 67.89 & 63.83 & 75.20 \\ \midrule
ROME & 19.57 & 0.00 & 26.83 & 0.00   \\ 
MEMIT & 19.74 & 0.00 & 25.51 & 0.00  \\ 
AlphaEdit & 20.88  & 0.00 & 26.14 & 0.00 \\ 
UltraEdit &  57.25 & 52.63 & \textbf{63.01} & \textbf{72.01}   \\ 
CAKE & 42.26 & 9.10 & 52.47 & 16.53 \\ 
CAKE+ & \textbf{62.16} & \textbf{59.16} & 58.23 &  60.05 \\ 
\midrule
\midrule
\textit{Qwen2.5-7B-Ins} & 82.31 & 33.39 & 71.80 & 82.26 \\ 
\midrule
ROME &  20.22 & 0.00 & 23.67 & 0.00  \\ 
MEMIT & 19.25 & 0.00 & 24.65 & 0.00 \\ 
AlphaEdit &  76.72 & 50.44 & 68.59 & 76.72  \\ 
UltraEdit &  79.44 & 21.61 & 69.56 & \textbf{76.88}   \\ 
CAKE & 68.47 & 46.43 & 65.48 &  47.84\\ 
CAKE+ & \textbf{79.44} & \textbf{51.16} & \textbf{69.91} & 67.55  \\ \bottomrule
\end{tabular}
}
\caption{\textbf{Locality Performance} on several general benchmarks of \OurMethod~and other editing methods.}
\vspace{-8pt}
\label{tab:locality}
\end{table}
Our method, CaKE+, demonstrates superior overall performance compared to existing lifelong editing baselines, including AlphaEdit, UltraEdit, and WISE, across diverse benchmarks and model architectures.
The improvement in Portability is universal. As shown in the table ($\Delta$ rows), CaKE+ improves Portability across nearly all splits, with a notable +17.40\% on WikiBigEdit (LLaMA-3) compared to CAKE. This suggests that our circuit-level edits successfully integrate into the model's internal logic rather than merely memorizing surface-level patterns.
Other models' performance is usually worse than the original model.
CaKE+ also shows better performances under the Efficacy and Generality.
We observe a dramatic improvement over the second-best method, \textsc{UltraEdit}. CaKE+ achieves 75.00\% Efficacy and 70.50\% Generalization, surpassing \textsc{UltraEdit} by +27.6\% and +25.3\% respectively.
While CaKE+ significantly improves knowledge propagation, it maintains competitive Locality (Loc.). On HalluEditBench (LLaMA-3), while slightly lower than UltraEdit, our Locality remains robust (33.30\%). Notably, on WikiBigEdit (LLaMA-3), CaKE+ achieves a Locality of 7.10\%, outperforming almost all baselines.
\subsection{General Performance Retain}\label{sec:com_sparse}
A hallmark of robust knowledge editing is the ability to acquire new information  without degrading existing reasoning capabilities. 
Ideally, an edit should be `surgical', altering only the targeted knowledge while leaving the model's broader competencies intact.
Hence, we evaluates the post-edit models across four established benchmarks that probe diverse reasoning abilities: CommonsenseQA~\cite{talmor2019commonsenseqa}, BigBenchHard~\cite{suzgun2023challenging}, MMLU~\cite{mmlu}, and GSM8K~\cite{cobbe2021training}. 
These benchmarks collectively measure commonsense reasoning, complex multi-step problem solving, broad academic knowledge, and mathematical proficiency.

The quantitative results are summarized in Table~\ref{tab:locality}. 
Methods that modify early-layer MLPs or rely on specific rank constraints (e.g., ROME, MEMIT, and AlphaEdit) suffer from severe performance collapse on complex reasoning tasks.
As shown in the LLaMA3-8B results, these methods drop to near-zero accuracy ($0.00$) on BBH and GSM8k, indicating that the edits severely damage the model's internal reasoning circuitry.
In contrast, \OurMethod~demonstrates robust retention of general capabilities. 
On the Qwen2.5-7B benchmark, \OurMethod~achieves the best performance among all editors on CSQA ($79.44$), BBH ($51.16$), and MMLU ($69.91$).
However, \OurMethod does incur a greater performance drop than UltraEdit on the mathematical reasoning benchmark GSM8K. Moreover, all current editing methods,including ours,lead to some degree of degradation compared to the original, unedited model. We believe mitigating this universal performance decline represents a critical direction for future research. \looseness=-1

\begin{table}
    \centering
    \resizebox{0.5\textwidth}{!}{
    \begin{tabular}{c|cccc}
       \toprule
        WikigBigEdit & Eff.$\uparrow$ & Gen.$\uparrow$ & Por.$\uparrow$ & Loc.$\uparrow$ \\
       \midrule
       original LoRA
       & 26.90 & 20.65 & 14.30 & 3.60   \\
       w/o circuit-aware data
       &  27.40  & 20.10 & 10.90  & 3.60 \\
       w/o circuit localization
       & 34.30 & 29.10 & 18.80 & 5.00   \\
       w/o KL loss
       &  {46.60}  & {17.50}  & {13.92} & {6.10}\\
       full model 
       & \textbf{53.60}  & \textbf{42.70} & \textbf{18.90} & \textbf{6.80}  \\
       \bottomrule
    \end{tabular}
    }
    \caption{Ablation study on WikibigEdit the dataset on Qwen2.5-7b-Instruct. Eliminating the KL loss, circuit identification, and training the circuit-aware data are all factors that negatively impact the final outcome. Our model not only ensures sequential-level stable performance but also yields the most optimal results.}
    \label{tab:ablation}
\end{table}
\begin{table}
\centering
\small
\caption{Results in SimpleQA and AntileakBench}
\label{tab:application}
\resizebox{0.45\textwidth}{!}{
\begin{tabular}{lcc}
\toprule
\textbf{Model} & \textbf{SimpleQA} & \textbf{AntileakBench} \\
\midrule
Llama3-8B & 5.50 &  4.27 \\
LoRA & 0.00 & 0.00 \\
AlphaEdit & 14.44 & 0.00 \\
CaKE & 20.51 &  39.24 \\
CaKE+ & \textbf{25.15} & \textbf{41.81} \\
\midrule
Qwen2.5-7B & 4.44 & 4.27 \\
LoRA & 0.00 & 0.00 \\
AlphaEdit & 25.67 & \textbf{36.02} \\
CaKE & 13.64 & 29.83 \\
CaKE+ & \textbf{26.26} & 31.05 \\
\bottomrule
\end{tabular}
}
\end{table}
\subsection{Ablation Analysis}
\label{sec:ablation}
To validate the contribution of each component in \OurMethod, we conduct a component-wise ablation study on the WikiBigEdit benchmark. We investigate three key design choices: the use of circuit-aware training data, the surgical targeting of critical layers, and the KL-divergence regularization. The quantitative results are summarized in Table~\ref{tab:ablation}.

\noindent\textbf{Impact of Circuit-Aware Data.}
By removing the circuit-aware data augmentation and using standard instruction tuning data instead (Row: \textit{w/o circuit-aware data}), we observe a decline in \textit{Generalization}, which suggests that circuit-aware data bridges the gap between the specific edit and the model's internal representation.

\noindent\textbf{Circuit Targeting vs. Full-Layer Tuning.}
A core premise of CaKE+ is that editing should be restricted to critical components (FFNs and specific heads). 
When we disable this localization and apply updates to the full layers or random components (Row: \textit{w/o circuit localization}), the performance drops significantly. This confirms that indiscriminate updating dilutes the editing signal and increases the risk of overfitting to the specific prompt.

\noindent\textbf{Efficiency of KL-Divergence Constraint.}
Finally, we assess the role of the KL-divergence loss in maintaining stability. As shown in Table~\ref{tab:ablation} (Row: \textit{w/o KL loss}), removing this constraint leads to a degradation in \textit{Locality} and \textit{Portability}. 

\begin{figure*}
    \centering
    \includegraphics[width=\linewidth]{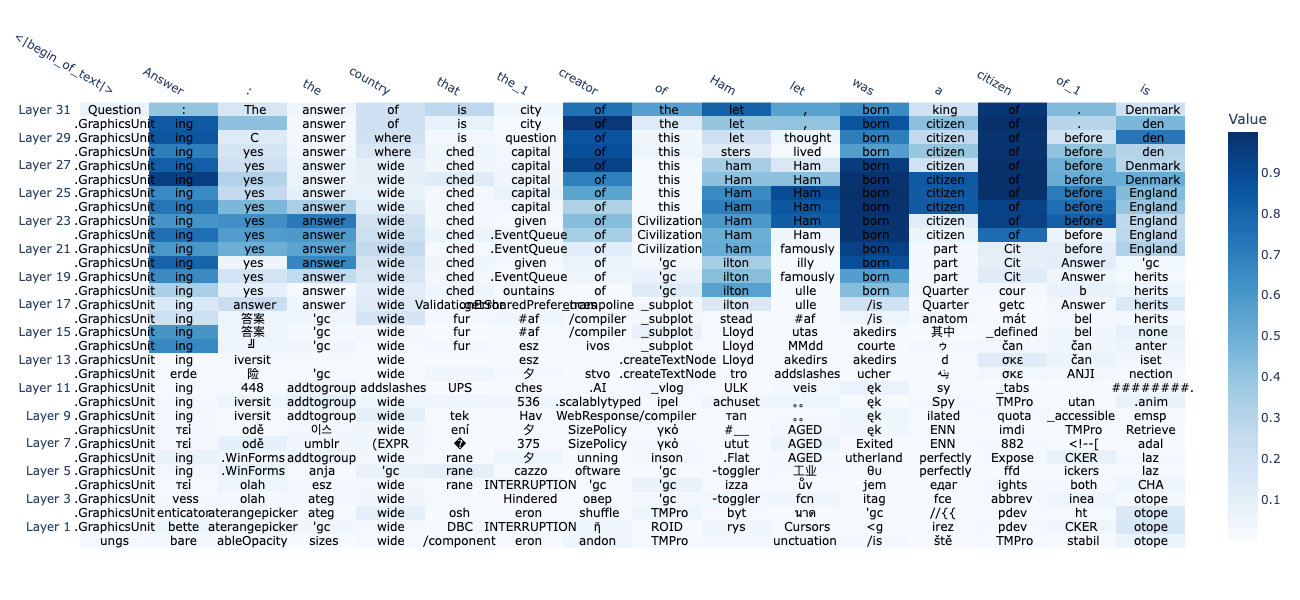}
    \caption{\textbf{Visualization of Circuit Competition.} A logit lens analysis of a multi-hop reasoning failure. For the prompt The country that the creator of Hamlet was a citizen of'', the model successfully identifies the correct answer England'' in intermediate layers (L23--L25). However, due to circuit competition from the distractor entity Hamlet'', the model shifts its prediction to Denmark'' in the final layers (L27--L31).}
    \label{fig:failure}
\end{figure*}
\begin{figure}
    \centering
    \includegraphics[width=\linewidth]{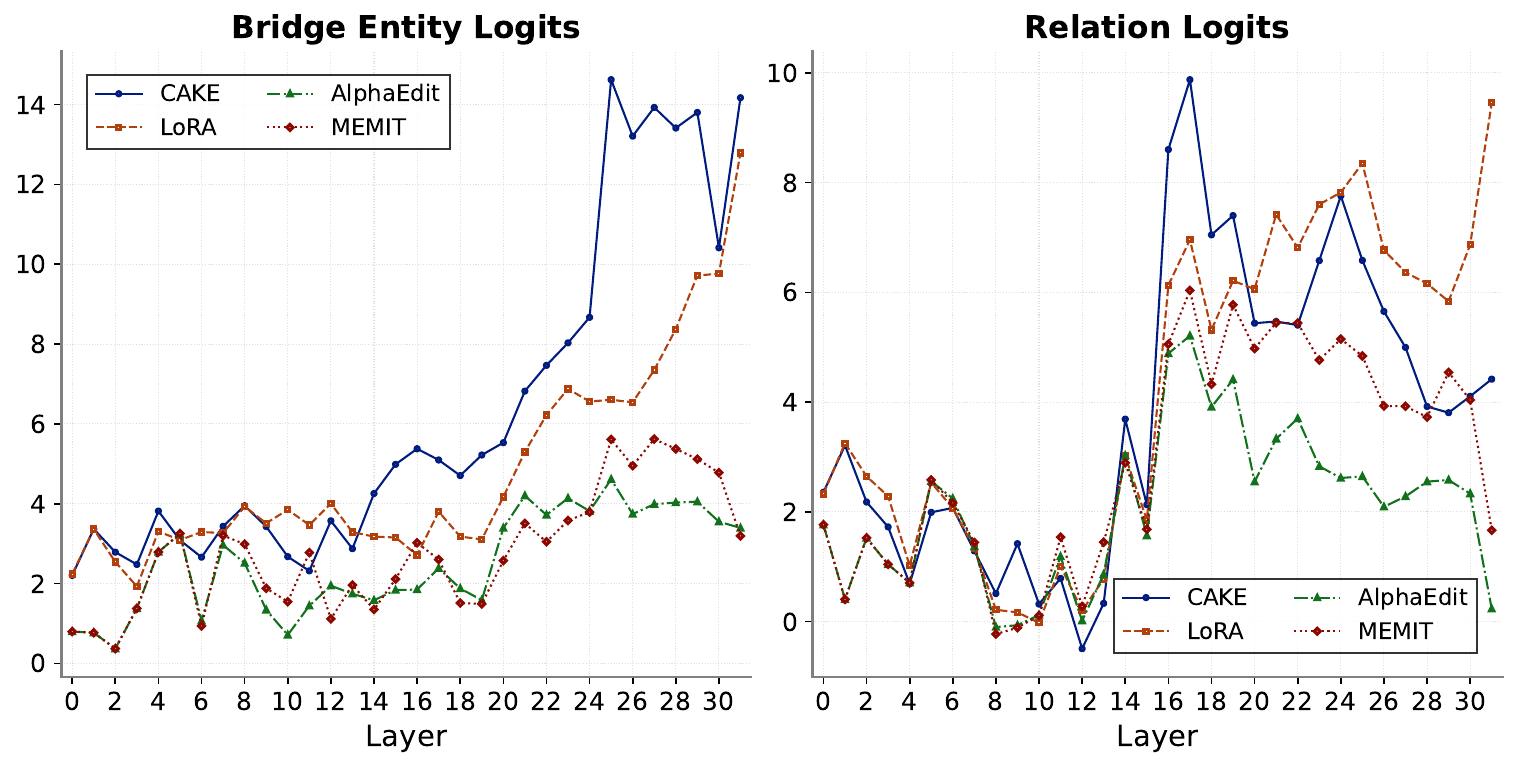}
    \caption{$e_2$ and $r_2$'s logits at $t_2$ in models after different knowledge editing methods.}
    \label{fig:case}
\end{figure}
\subsection{Knowledge Editing enables Realistic Fact Updates}\label{sec:application}
Beyond correcting errors, a critical frontier for Knowledge Editing (KE) is the efficient injection of \textit{new} knowledge, such as information that appears less from the model's pre-training corpus (long-tail data) or has emerged recently (temporal data).
To evaluate the practical utility of knowledge editing in these realistic scenarios, we stream updates to the model sequentially and evaluate its ability to retain and utilize this new information without retraining.
We utilize two challenging datasets representing distinct real-world applications:
SimpleQA~\cite{simpleqa} consists of questions about rare entities or obscure facts likely missing from standard pre-training corpora.
We utilize the \textit{SimpleQA-verified} subset to ensure factual correctness and remove duplicates. 
AntiLeakBench~\cite{AntiLeakBench} is a time-aware dataset designed to test a model's ability to adapt to evolving information.
This serves as a proxy for a ``real-time knowledge update'' system where the model must assimilate breaking news or changed world states.

The results are summarized in Table~\ref{tab:application}. 
In the continual learning setup, naive fine-tuning on small batches of new knowledge suffers from severe \textit{catastrophic forgetting} and \textit{format collapse}. 
The model overfits to the raw factual content of the most recent edit, losing its instruction-following ability to generate coherent answers for the evaluation.
Existing editing methods like AlphaEdit provide improvements over the base model ($14.44\%$ on SimpleQA), but they struggle to robustly implant entirely new knowledge.
In contrast, our proposed methods, \textbf{CaKE+}, achieve better performance. 
\OurMethod~ achieves $\mathbf{25.15\%}$ on SimpleQA and $\mathbf{41.81\%}$ on AntiLeakBench.

\vspace{-1em}
\subsection{Success Circuit Construction}
In this section, we examine instances where \textbf{\OurMethod~successfully reconstructs the multi-hop reasoning circuit while other methods fail}. We analyze a two-hop query: ``The capital city of the country that Eddie Mathews was a citizen of is''.
Here, the requested edit is the tuple \emph{(Eddie Mathews, citizenship, United States $\rightarrow$ United Kingdom)}, creating a counterfactual scenario where the updated model should output `London'.
While \OurMethod~correctly predicts London', baseline methods fail: MEMIT predicts Moscow', AlphaEdit outputs Birmingham', and LoRA generates not known'.
To investigate the root cause of these disparities, we analyze the internal representation dynamics of each method.
Specifically, we track \emph{whether the updated model successfully propagates the bridge entity $e_2$ and the second relation $r_2$ to the final token position $t_2$.}

Figure~\ref{fig:case} compares the logits of $e_2$ and $r_2$ at position $t_2$ across different editing methods.
As shown in the left panel, \OurMethod~generates significantly stronger logits for the bridge entity $e_2$ in the later layers (L20--L32) compared to AlphaEdit, MEMIT, and LoRA. 
This confirms \OurMethod's ability to propagate the necessary intermediate information to the target position.
Similarly, the right panel shows that \OurMethod~maintains robust $r_2$ logits, particularly around the critical ``middle layers'' (L14--L18), indicating a stable circuit construction that effectively links the bridge entity to the final answer.

\subsection{Failure Construction Case}
In the multi-hop reasoning, we view several failure cases to see how the language model made mistakes for reasoning and we see it as the \textbf{circuit competition}.
We observe that the model frequently outputs incorrect answers driven by explicit entities appearing in the intermediate steps, rather than the implicit bridge entity. Take the query The country that the creator of Hamlet was a citizen of'' as an example. The intended bridge entity is William Shakespeare'' (pointing to England''). However, the explicit entity Hamlet'' acts as a distractor, influencing the model to generate Denmark''. As illustrated in Figure~\ref{fig:failure}, the model's internal representations correctly decode to England'' in the middle layers (e.g., Layers 23–25). However, this correct signal is suppressed in subsequent layers (Layer 27 onwards), where the distraction prevails, resulting in the final incorrect output ``Denmark''.
We believe further analysis of such internal competition dynamics is essential for building better knowledge-editing systems. \looseness=-1

\vspace{-1em}
\section{Conclusion}
\label{sec:conclusion}
In this paper, we propose a new sequential editing method, \OurMethod, that enables LLMs to learn new knowledge and generalize it for multi-hop reasoning for thousands of times.
Inspired by the circuit analysis, we have shown that the model conducts reasoning via the intrinsic knowledge circuit in the procedure, and previous FFN-based editing fails to generalize the new knowledge into the circuit.
Experiments on multi-hop-based knowledge editing datasets have shown that the CaKE+ can improve the performances on the new knowledge learning, especially on the reasoning ability.
CaKE+ shows the new potential for keeping LLMs up-to-date and evolving over time.



\bibliographystyle{IEEEtran}
\bibliography{main}

\end{document}